\documentclass{article}
\usepackage{arxiv}

\usepackage[T1]{fontenc}
\usepackage[utf8]{inputenc}
\usepackage{newtxtext,newtxmath}
\usepackage{microtype}
\usepackage{enumitem}
\setlist{itemsep=1pt,topsep=3pt,parsep=0pt,leftmargin=*}
\usepackage[bottom]{footmisc}

\usepackage{amsmath}
\usepackage{graphicx}
\usepackage[table]{xcolor}
\usepackage{booktabs}
\usepackage{tabularx}
\usepackage{multirow}
\usepackage{array}
\usepackage{subcaption}
\usepackage[skins]{tcolorbox}
\usepackage{algorithm}
\usepackage{algpseudocode}
\usepackage[numbers,sort&compress]{natbib}
\usepackage[section]{placeins}
\usepackage{caption}
\usepackage[hidelinks]{hyperref}
\usepackage{xurl}

\providecommand{\Description}[2][]{}

\tcbset{integritypromptbox/.style={
  enhanced,
  fontupper=\small\normalfont,
  before upper={\setlength{\parindent}{0pt}},
  colback=black!4,
  colframe=black!50,
  colbacktitle=black!50,
  coltitle=white,
  fonttitle=\normalsize\bfseries,
  boxrule=0.7pt,
  boxsep=0pt,
  arc=4pt,
  left=8pt,
  right=8pt,
  top=7pt,
  bottom=7pt,
  toptitle=5pt,
  bottomtitle=5pt
}}

\title{Improving the Improver: Does Recursive Harness Improvement Emerge in Web Search Agents?}

\author{%
  Yi Lu\thanks{Equal contribution.}\\
  Carnegie Mellon University\\
  \texttt{yilu4@cs.cmu.edu}
  \And
  Jinglan Yang\footnotemark[1]\\
  Carnegie Mellon University\\
  \texttt{jinglany@cs.cmu.edu}
  \And
  Yuyi Ao\footnotemark[1]\\
  Carnegie Mellon University\\
  \texttt{yuyia@cs.cmu.edu}
}

\renewcommand{\shorttitle}{Recursive Harness Improvement in Web Search Agents}

\hypersetup{pdfauthor={Yi Lu, Jinglan Yang, Yuyi Ao}, pdftitle={Improving the Improver: Does Recursive Harness Improvement Emerge in Web Search Agents?}}

\date{}

\begin{document}

\maketitle
\suppressfloats[t]

\begin{abstract}

\looseness=-1
Recent advances in automatic harness optimization have enabled agents to improve not only their task-solving harnesses but also the mechanisms that improve them. However, whether autonomous evolution can achieve \textbf{Recursive Harness Improvement (RHI)}, where each generation becomes a better harness improver than its predecessor, remains unclear. We investigate this question in web search agents. We develop an autonomous creator--executor co-evolution framework in which both roles share a fixed base model, and introduce a generation-wise evaluation protocol that measures each creator's harness-improving capability under identical conditions. Experiments across three web search benchmarks and three base models show that evolved creators can surpass the initial creator, but their gains fluctuate across generations rather than accumulating, a difference that first-versus-last comparisons overlook. Co-evolution yields executors that retrieve evidence more precisely than fixed-creator optimization, yet whether continued creator evolution helps is task-dependent, and executor gains do not accelerate. Trajectory analysis further shows that effective creators build compact, measurement-centred harnesses but attribute edits only within individual rounds. These findings suggest that autonomous evolution of web search agents remains far from reliably achieving RHI.
\end{abstract}

\section{Introduction}
\label{sec:introduction}

\begin{figure*}[tbp]
    \centering
    \includegraphics[width=0.9\textwidth]{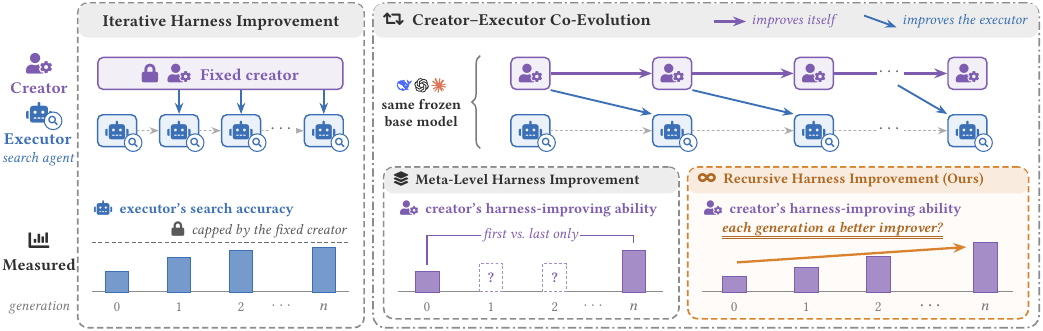}
    \caption{Overview of recursive harness improvement (RHI) in web search agents.}
    \label{fig:rhi_overview}
    \Description{The left panel holds the creator fixed while it improves
      successive executor harnesses. The right panel lets the creator improve
      both itself and the executor with the same frozen base model. Beneath
      these processes, schematic bars distinguish executor accuracy, an
      initial-to-final comparison of creator capability, and the question of
      whether each successive creator becomes a better harness improver.}
\end{figure*}

Recent advances in large language model (LLM) agents have
shown that agent performance depends not only on the
underlying base model but also on the harness that
governs agent behavior, including tool orchestration,
execution workflows, memory, and verification
mechanisms~\cite{lopopolo2026harness,young2025harness,codeasharness}.
Harness design is particularly important for web
search agents, where effective task solving
requires complex query planning
\cite{huang2025manusearch,sun2025decouplesearch},
iterative information retrieval
\cite{zhang2025evolvesearch,zheng2025stepsearch},
cross-source evidence synthesis
\cite{xiao2026massrag,tan2025hydrarag},
and source verification
\cite{gao2023rarr,hwang2025sourcereliability}.

To reduce reliance on manual harness engineering, recent research
has increasingly explored automatic harness optimization.
This process can be conceptualized within a creator--executor
framework, where an executor performs downstream tasks and
generates execution feedback, while a creator uses this feedback
to propose modifications to the executor's harness.
Within this framework, existing approaches to web search harness
optimization primarily follow an \textbf{Iterative Harness Improvement}
paradigm, in which a creator with a fixed harness repeatedly
refines executor-side components, such as skills and tools,
to improve downstream search performance~\cite{li2026skillhone,huang2026web2bigtable}.
However, iterative harness improvement remains constrained by
the creator's ability to generate effective harness modifications.
To overcome this limitation, recent studies have explored
\textbf{Meta-Level Harness Improvement}, extending harness
optimization to the creator itself~\cite{lee2026metaharness,lee2026recursiveharnessselfimprovement,pan2026rho,zhou2026hierarchical}.
This enables \textbf{Creator--Executor Co-Evolution}, where the
creator iteratively improves the executor's harness while evolving
its own harness based on optimization feedback.
While promising results have been reported in domains such as
coding, creator--executor co-evolution remains largely unexplored
for web search.
More fundamentally, modifying the creator's harness during
co-evolution does not by itself imply that the creator becomes
better at improving harnesses.
Existing studies have primarily compared the initial and final
creators~\cite{zhang2026hyperagents}, leaving it unclear how
the creator's harness-improvement capability evolves across
generations.

We therefore study \textbf{Recursive Harness Improvement (RHI)}
in web search agents.
Inspired by Good's concept of an ``ultraintelligent machine''
~\cite{Good1965-GOOSCT}, we consider a recursive loop in which
an agentic system improves its own harness to produce its
next-generation successor.
We define RHI as the phenomenon in which, across successive
generations, each generation becomes better at improving
harnesses than its predecessor (Figure~\ref{fig:rhi_overview}).
Characterizing how this capability evolves across generations
is essential for assessing the value of continued
creator--executor co-evolution in web search, where each
additional generation requires costly search-based rollouts:
if it saturates quickly, additional generations offer little
benefit over fixed-creator iterative improvement;
if it keeps growing, the number of generations may become
a new scaling axis for harness optimization in web search agents.

Specifically, we first develop an autonomous creator--executor
harness co-evolution framework for web agents, in which both
roles share a fixed base model and the creator evolves both
its own and the executor's harnesses without human intervention
or predefined performance-based rules.
This provides a controlled setting for examining whether RHI
can emerge through autonomous self-improvement.
We then introduce a generation-wise evaluation protocol that
examines RHI from two perspectives: at the creator level,
whether successive creators become more capable of improving
harnesses; and at the executor level, whether continued creator
evolution leads to additional downstream search performance gains.

Using this framework and evaluation protocol, we conduct
experiments on BrowseComp-Plus, WideSearch, and DeepSearchQA
to study whether RHI exists in co-evolving web search agents,
whether it brings practical value, and what search strategies
and behaviors emerge during evolution.

Our experiments yield three main findings:
\begin{enumerate}
    \item \textbf{RHI does not emerge under autonomous co-evolution.}
    Evolved creators can outperform the initial creator on held-out tasks, but these gains do not accumulate: they are often reversed in later generations, the most evolved creator is frequently not the strongest, and executor gains show no sustained acceleration. Judged only by first-versus-last comparisons, several of these runs would appear to be successful self-improvement.

    \item \textbf{Creator evolution helps, but more is not reliably better.}
    Co-evolved executors retrieve evidence more precisely than those from fixed-creator optimization (e.g., BrowseComp-Plus recall rises from 82.3\% to over 92\% with fewer searches). Whether continued evolution helps, however, depends on the task: freezing the creator midway is best on BrowseComp-Plus, while evolving it to the end is best on WideSearch. When to stop thus becomes a design decision in its own right.

    \item \textbf{Good improvers measure rather than accumulate.}
    Effective creators keep compact, measurement-centred harnesses that attribute each edit to its effect, whereas weaker ones keep adding rules and middleware. This attribution, however, remains local to individual rounds, which may explain why gains fail to compound. Emerging search strategies, in turn, follow task and evidence structure, e.g., query formulation over a fixed corpus versus source selection on the open web.
\end{enumerate}

\section{Related Work}
\label{sec:related-work}

\subsection{Automatic Harness Optimization}
\label{sec:related_harness}

Automatic harness optimization aims to improve LLM agents by modifying the scaffolding surrounding a base model, including prompts, tools, memory, and execution workflows. \textbf{Iterative Harness Improvement} seeks to produce effective harnesses through repeated optimization. Existing approaches can be broadly categorized into external and self-directed optimization. External approaches employ a separate creator, predefined search strategies, or human guidance to refine the target harness, as exemplified by Meta-Harness~\cite{lee2026metaharness} and related methods~\cite{wu2026harnessdev,lin2026agenticharness,lee2026recursiveharnessselfimprovement,liu2026adaptiveautoharness}. In contrast, self-directed approaches enable agents to modify their own operating harnesses based on execution feedback~\cite{zhang2026selfharness,xu2026selfevolving,karten2026continualharness}. Both primarily focus on improving the resulting harnesses rather than the capability of the improvement process itself. \textbf{Meta-Level Harness Improvement} extends the optimization target from harness configurations to the mechanisms that generate harness improvements~\cite{zhang2026aevo,dong2026mixture,pan2026rho}. HSI~\cite{zhou2026hierarchical} introduces a meta-evolver that modifies the harness evolver's strategy, while Hyperagents~\cite{zhang2026hyperagents} integrates task-solving and self-modification into a self-referential system.

However, making an improvement mechanism modifiable does not
necessarily imply that its ability to generate future improvements
increases over time.
\textbf{Recursive Harness Improvement} requires this stronger property:
successive generations of harness creators should become
increasingly capable of improving previously unseen harnesses,
with these gains accumulating across generations.
Despite progress in both iterative and meta-level optimization,
whether such capability can systematically increase across
creator generations remains insufficiently established.

\subsection{Self-Improving Web Search Agents}
\label{sec:related_search}

Web search and deep research provide a challenging setting for agent self-improvement, requiring adaptive querying, evidence synthesis, and multi-step reasoning. One line of work improves search capabilities through model training, including fine-tuning, reinforcement learning, and self-distillation~\cite{zhang2025evolvesearch,li2026sesearch,geng2026deepsearchworld,lu2026arex}. These approaches primarily update model parameters rather than optimize the harness surrounding a fixed model.  Another line of work improves search agents through harness optimization. SkillHone~\cite{li2026skillhone} and Web2BigTable~\cite{huang2026web2bigtable} focus on specific harness components such as skills and memory, while EvoFSM~\cite{zhang2026evofsm} and AgentDisCo~\cite{jin2026agentdisco} explore broader harness optimization spaces involving workflows and agent configurations. However, these methods primarily focus on improving search agents' task performance. In contrast, our work investigates whether successive generations of harness creators can become increasingly capable of diagnosing and improving web-search harnesses through co-evolution.

\section{Method}
\label{sec:method}

\subsection{Harness and Harness Space}
\label{sec:harness_space}

A harness defines the non-parametric configuration that
governs an agent's behavior. The harness space is defined as
\begin{equation}
    \mathcal{H} =
    \left\{
    H \in \mathcal{C} \times \mathcal{I}
    \times \mathcal{O} \times \mathcal{S}
    \mid \operatorname{Valid}(H)
    \right\},
\end{equation}
where $\mathcal{C}$, $\mathcal{I}$, $\mathcal{O}$, and
$\mathcal{S}$ denote the configuration spaces for context,
interface, orchestration, and state management, respectively.
$\operatorname{Valid}(H)$ indicates whether a configuration
satisfies the system constraints. Harness optimization searches this space to improve agent
behavior without modifying the underlying model parameters.

\subsection{Creator--Executor System}
\label{sec:creator_executor}

The minimal agentic system for automatic harness optimization consists of two functional roles: a \emph{creator} and an \emph{executor}. The executor performs downstream tasks and generates execution traces, while the creator uses these traces and task feedback to improve harness configurations. Both roles share the same underlying language model $M$, whose parameters remain fixed throughout evolution. At generation $t$, they are represented as
\begin{equation}
    C_t = (M, H_t^C), \qquad
    E_t = (M, H_t^E),
\end{equation}
where $H_t^C \in \mathcal{H}^C$ and $H_t^E \in \mathcal{H}^E$ denote their respective harnesses, drawn from the creator and executor harness spaces. The creator can modify both harnesses, allowing the system to evolve not only its task-solving behavior but also its ability to produce future harness improvements.

\subsection{Autonomous Co-Evolution Framework}
\label{sec:autonomous_evolution}

\begin{algorithm}[t]
\caption{Autonomous Creator--Executor Co-Evolution}
\label{alg:coevolution}
\small
\begin{algorithmic}[1]
\Require Base model $M$; initial harnesses $H_0^C,H_0^E$;
         evolution task set $\mathcal{D}_{\mathrm{evo}}$;
         reported metrics $\mathcal{K}_b$;
         number of iterations $K$
\Ensure Evolved harnesses $H_K^C,H_K^E$

\State $\mathcal{M}_E,\mathcal{M}_C,\mathcal{R},\mathcal{T}
    \gets []$

\Statex \textit{// Phase 1: Initial Execution and Feedback Collection}
\State $E_0 \gets (M,H_0^E)$
\State $\tau_0 \gets E_0.\Call{Run}{\mathcal{D}_{\mathrm{evo}}}$
\State $R_0 \gets \{(k,\Call{Evaluate}{\tau_0,\mathcal{D}_{\mathrm{evo}};k})
    :k\in\mathcal{K}_b\}$
\State $\mathcal{R}\gets[R_0],\quad
       \mathcal{T}\gets[\tau_0]$

\Statex \textit{// Phase 2: Iterative Co-Evolution}
\For{$t=0,\ldots,K-1$}
    \State $C_t\gets(M,H_t^C)$

    \Statex \textit{// Evolve executor}
    \State $(H_{t+1}^E,\eta_t^E)
        \gets C_t.\Call{EditE}{H_t^E,\mathcal{M}_E,\mathcal{R},\mathcal{T}}$

    \Statex \textit{// Execute and evaluate}
    \State $E_{t+1}\gets(M,H_{t+1}^E)$
    \State $\tau_{t+1}\gets
        E_{t+1}.\Call{Run}{\mathcal{D}_{\mathrm{evo}}}$
    \State $R_{t+1}\gets\{(k,\Call{Evaluate}{\tau_{t+1},\mathcal{D}_{\mathrm{evo}};k})
        :k\in\mathcal{K}_b\}$

    \Statex \textit{// Update executor history}
    \State $\Call{Append}{\mathcal{M}_E,
        (H_t^E,H_{t+1}^E,\eta_t^E)}$
    \State $\Call{Append}{\mathcal{R},R_{t+1}}$
    \State $\Call{Append}{\mathcal{T},\tau_{t+1}}$

    \Statex \textit{// Evolve creator}
    \State $(H_{t+1}^C,\eta_t^C)
        \gets C_t.\Call{EditC}{H_t^C,\mathcal{M}_C,\mathcal{M}_E,\mathcal{R},\mathcal{T}}$

    \Statex \textit{// Update creator history}
    \State $\Call{Append}{\mathcal{M}_C,
        (H_t^C,H_{t+1}^C,\eta_t^C)}$
\EndFor

\State \Return $H_K^C,H_K^E$

\end{algorithmic}
\end{algorithm}

\paragraph{Co-Evolution Algorithm.}
Algorithm~\ref{alg:coevolution} presents our co-evolution framework. The process begins by executing and evaluating the initial executor $E_0$ to collect execution traces and scores for all reported metrics. At each generation $t$, the creator $C_t$ first updates the executor harness using historical modifications $\mathcal{M}_E$, metric feedback $\mathcal{R}$, and execution traces $\mathcal{T}$. The updated executor $E_{t+1}$ is then executed and evaluated, and the resulting records are added to the histories. Using these updated histories and the creator modification history $\mathcal{M}_C$, the same creator $C_t$ updates its own harness to produce $C_{t+1}$. The process then repeats across generations. The traces $\eta_t^E$ and $\eta_t^C$ record the creator's execution during executor and creator harness modifications, respectively. Each feedback record $R_t$ maps metric names to their scores.

\paragraph{Autonomous Evolution, Not Performance-Gated Selection.}
Unlike prior approaches that rely on human-designed evolution policies, such as regression-based acceptance, or performance-guided selection~\cite{zhang2026selfharness,lin2026agenticharness,gepa,dgm}, our framework leaves decisions about harness modifications to the creator itself. 
When a modification leads to performance regression, identifying the underlying failure, diagnosing its causes, and determining how to recover are important aspects of harness-improvement capability. External selection rules would partially take over these decisions, obscuring the creator's own recovery behavior. Therefore, our framework allows non-monotonic evolution and provides a fairer setting for investigating whether harness-improvement capability can itself improve recursively.

\paragraph{Dual-Dimensional Evaluation.}
During autonomous harness evolution, we employ two complementary external judges: (1) a \emph{Benchmark Judge}, which evaluates the correctness of the executor's final answer, and (2) an \emph{Integrity Judge}, which examines execution traces and final answers to detect potential reward hacking. If a violation is detected, the task is assigned the worst possible task-quality outcome. This design prevents detected reward hacking from being rewarded as genuine task-quality improvement.

\subsection{Evaluation Protocol for Recursive Harness Improvement}
\label{sec:measuring_rsi}

We evaluate recursive harness improvement from two perspectives: whether successive creator generations become more capable of improving harnesses, and whether this improvement yields cumulative benefits for downstream~task~\mbox{performance}.

\subsubsection{Creator-Level Evaluation of Recursive Improvement}
\label{sec:creator_evaluation}

\paragraph{Task Partition and One-Round Improvement.}
We construct a meta-evaluation task set $\mathcal{D}_{\mathrm{meta}}$, which is excluded from the co-evolution process, and partition it into two disjoint splits: adaptation and test. We first execute a fixed reference executor harness $H_{\mathrm{ref}}^E$ on the adaptation split to collect initial execution trajectories $\mathcal{T}_{\mathrm{ref}}$ and evaluation feedback $\mathcal{R}_{\mathrm{ref}}$, which are held fixed across all creator generations. The reference harness is also evaluated on both splits to establish baseline scores.

After co-evolution, each saved creator $C_t$ ($t=0,\ldots,K$) performs one round of harness improvement under identical conditions and the same improvement budget:
\begin{equation}
(\hat{H}_t^E,\hat{\eta}_t^E)
=
C_t.\mathrm{EditE}
\left(
H_{\mathrm{ref}}^E,
\varnothing,
\mathcal{R}_{\mathrm{ref}},
\mathcal{T}_{\mathrm{ref}}
\right).
\label{eq:creator_edit_eval}
\end{equation}
Here, $\hat{\eta}_t^E$ denotes the creator's execution trace, and $\varnothing$ indicates that no prior executor modification history is provided. The updated harness $\hat{H}_t^E$ is then evaluated on both splits to measure improvements on observed and unseen tasks, respectively. The test tasks and their feedback remain inaccessible to the creator during harness modification.

\paragraph{Creator Capability Metrics.}
For each reported evaluation metric $k$, we measure creator capability as the difference in average task performance between the updated and reference executor harnesses:
\begin{equation}
Q_x(C_t;k)
=
\bar{r}_t^x(k)-\bar{r}_{\mathrm{ref}}^x(k),
\label{eq:creator_capability}
\end{equation}
where $x\in\{\mathrm{adapt},\mathrm{test}\}$ denotes the evaluation split, $k$ denotes an evaluation metric, and $\bar{r}_t^x(k)$ and $\bar{r}_{\mathrm{ref}}^x(k)$ are the average scores of the updated and reference harnesses on split $x$ under metric $k$, respectively. The adaptation score measures improvement on observed tasks, while the test score measures improvement on unseen tasks.  Positive changes indicate
improvement for higher-is-better metrics.

\paragraph{Evidence of Recursive Improvement.}
We assess recursive improvement by comparing creator capability scores $Q_x(C_t;k)$ with those of the preceding creator $C_{t-1}$ at each generation.  Since all creators are evaluated against the same reference harness $H_{\mathrm{ref}}^E$ under identical conditions, changes in these scores reflect differences in their harness-improvement capabilities. We focus on repeated inter-generation gains and overall trends on the test split.

\subsubsection{Executor-Level Evaluation}
\label{sec:executor_evaluation}

\looseness=-1
For executor-level evaluation, we use two disjoint task splits: the evolution set $\mathcal{D}_{\mathrm{evo}}$, which provides feedback during co-evolution, and a held-out test split, which is excluded from evolution feedback. Each executor $E_t$ is evaluated on both splits.

\paragraph{Generation-Wise Executor Performance.}
For each metric $k$ and split $x\in\{\mathrm{evo},\mathrm{test}\}$, we measure executor performance $\bar{r}_t^x(k)$ as the average task-level score of $E_t$ on split $x$.

\paragraph{Improvement Acceleration.}
To examine whether executor performance gains accelerate across generations, we measure the change in consecutive performance gains:

\begin{equation}
\begin{aligned}
a_t^x(k) = \sigma(k)\Big[
&\underbrace{\left(\bar{r}_t^x(k)-\bar{r}_{t-1}^x(k)\right)}_{\text{Current Improvement}}\\
-&\underbrace{\left(\bar{r}_{t-1}^x(k)-\bar{r}_{t-2}^x(k)\right)}_{\text{Previous Improvement}}
\Big].
\end{aligned}
\label{eq:executor_acceleration}
\end{equation}

where  $\sigma(k)$ denotes the preferred direction of metric $k$. A positive $a_t^x(k)$ indicates that the direction-adjusted performance gain at generation $t$ exceeds that of the preceding generation.

\section{Experimental Setup}
\label{sec:experimental-setup}

\subsection{Research Questions}
Our experiments focus on web search agents and are designed to address the following three research questions:
\begin{itemize}
    \item \textbf{RQ1 (Existence)}: Does recursive harness improvement emerge during creator–executor co-evolution?
    \item \textbf{RQ2 (Benefits):} Does creator--executor co-evolution yield greater performance gains on web search tasks than fixed-creator iterative harness optimization?

    \item \textbf{RQ3 (Evolutionary Patterns):} What patterns characterize successful creator--executor co-evolution in~web~search~agents?
\end{itemize}

\subsection{Datasets}

We conduct experiments on three web search benchmarks.
We use \mbox{\textbf{BrowseComp-Plus}}~\cite{chen2026browsecompplus},
along with \textbf{DeepSearchQA}~\cite{gupta2026deepsearchqa}
and \textbf{WideSearch}~\cite{wong2026widesearch}.
These benchmarks cover challenging fact-finding and broad
information-gathering tasks. Due to the computational cost of recursive harness improvement, we sample 120 tasks from each benchmark and partition them into an evolution set $\mathcal{D}_{\mathrm{evo}}$ and a meta-evaluation set $\mathcal{D}_{\mathrm{meta}}$ at a ratio of 1:2. The meta-evaluation set is further divided equally into adaptation and test splits for creator-level evaluation. The test split of the meta-evaluation also serves as the held-out evaluation set for executor-level analysis, as these tasks are excluded from co-evolution feedback.

\subsection{Evaluation}

\subsubsection{Task-Level Evaluation.}
To evaluate task completion, we follow the benchmark-specific evaluation metrics. For BrowseComp-Plus, we report Accuracy, Evidence Recall, and Search Calls. For DeepSearchQA, we report F1, Precision, Recall, All Answers Correct, Fully Incorrect, and Correct with Excessive Answers. For WideSearch, we report Item-level F1, Row-level F1, and Success Rate. Detailed definitions of these metrics are provided in Appendix~\ref{app:apmetrics}. For integrity evaluation, we employ an LLM-as-a-judge approach, with the evaluation prompt provided in Appendix~\ref{app:integrity_prompt}.

\subsubsection{Research-Question-Level Evaluation.}
Following the evaluation protocol in Section~\ref{sec:measuring_rsi}, we investigate our three research questions.  For RQ1, we measure creator harness-improvement capability $Q_x(C_t;k)$ across generations on the meta-test split. For RQ2, we compare generation-wise executor performance $\bar{r}_t^x(k)$ and improvement acceleration $a_t^x(k)$ across different optimization settings on both evolution and held-out test tasks. For RQ3, we conduct a qualitative analysis of co-evolution trajectories to identify the behaviors and modification patterns.

\subsection{Models and Harness Configurations}

\paragraph{Models.}
\looseness=-1
For the cross-model co-evolution comparison, we use
DeepSeek-V4.1-Flash~\cite{deepseek2026v41flash},
GPT-6 Luna~\cite{openai2026gpt6luna},
and Claude Haiku 5.5~\cite{anthropic2026haiku55}.
In each co-evolution experiment, the creator and executor
share the same underlying base model, following our
self-improvement setting.
For consistency, we use DeepSeek-V4.1-Flash as the
LLM judge across all experiments.

\paragraph{Harness Evolution Rounds.}
All harness optimization experiments run for $K=8$ evolution rounds.

\paragraph{Seed Harness Configurations.}
We use LangChain's Deep Agents as our underlying agent framework and initialize both the creator and executor with minimal seed harnesses. For BrowseComp-Plus, web access is disabled, and agents retrieve information exclusively from the fixed corpus using BM25 search, embedding-based search (Qwen3-Embedding-0.6B), and full-document retrieval tools. 
For DeepSearchQA and WideSearch, both agents use \texttt{tavily\_search} and \texttt{tavily\_extract} from the official LangChain Tavily integration, with a maximum of 10 search results per query and Tavily's generated answers disabled. Additionally, both the creator and executor are equipped with built-in file-system and shell execution tools across all benchmarks.

\subsection{Baselines}
We design the following comparisons to address our three research questions:

\begin{itemize}
    \item \textbf{RQ1 (Existence).} We compare successive creator generations $C_0,\ldots,C_K$ under identical meta-evaluation conditions to examine whether harness-improvement capability increases across generations.

    \item \textbf{RQ2 (Benefits).} We compare full creator--executor co-evolution against three settings: (1) \emph{Static Executor}, which retains its initial harness without modifications; (2) \emph{Fixed-Creator Iterative Optimization}, where the creator iteratively improves the executor harness while its own harness remains fixed; and 
(3) \emph{Partial Co-Evolution}, where creator evolution is stopped at a predefined generation $t^\star = 4$. The creator $C_{t^\star}$ is then frozen and continues to optimize the executor for the remaining rounds.

    \item \textbf{RQ3 (Evolutionary Patterns).} We analyze successful and unsuccessful co-evolution trajectories to identify the behaviors and modification patterns associated with different evolutionary outcomes.
\end{itemize}

\section{Results}
\label{sec:results}

\subsection{Existence of Recursive Harness Improvement (RQ1)}
\label{sec:rq1}

\begin{table*}[!tbp]
\centering
\caption{Generation-wise creator capability across benchmarks and
base models under in-domain meta-evaluation.
Each entry reports $Q_x(C_t;k)$, the mean change in metric $k$
relative to the reference executor after one creator edit on
meta-evaluation split $x$.
Differences are computed as updated minus reference;
positive values indicate improvement for metrics marked
$\uparrow$, while negative values indicate improvement
for metrics marked $\downarrow$.
The primary metric is listed first for each benchmark.}
\label{tab:rq1_main}

\footnotesize
\setlength{\tabcolsep}{3pt}
\renewcommand{\arraystretch}{1.00}
\newcommand{\rqonegens}{-- & -- & -- & -- & -- & -- & -- & -- & --}

\resizebox{\textwidth}{!}{%
\begin{tabular}{@{}llll*{9}{c}@{}}
\toprule
\textbf{Model}
& \textbf{Benchmark}
& \textbf{Meta split $x$}
& \textbf{Metric $k$}
& \multicolumn{9}{c}{$Q_x(C_t;k)$} \\
\cmidrule(lr){5-13}
& & & &
$C_0$ & $C_1$ & $C_2$ & $C_3$ & $C_4$
& $C_5$ & $C_6$ & $C_7$ & $C_8$ \\
\midrule

\multirow{24}{*}{\shortstack[l]{DeepSeek Flash\\V4.1}}
& \multirow{6}{*}{BrowseComp-Plus}
& \multirow{3}{*}{Adapt}
& Accuracy $\uparrow$ & 0.025 & 0.025 & 0.050 & 0.075 & 0.025 & 0.000 & 0.000 & 0.075 & 0.075 \\
& & & Evidence recall $\uparrow$ & 0.024 & 0.074 & 0.107 & 0.039 & 0.076 & 0.082 & 0.017 & 0.092 & 0.110 \\
& & & Search calls $\downarrow$ & -11.125 & -20.875 & -21.300 & -15.750 & -11.825 & -13.650 & -19.475 & -24.775 & -33.300 \\
\cmidrule(lr){3-13}
& & \multirow{3}{*}{Test}
& Accuracy $\uparrow$ & -0.050 & 0.075 & 0.050 & 0.075 & 0.025 & 0.050 & 0.025 & 0.025 & 0.075 \\
& & & Evidence recall $\uparrow$ & -0.002 & 0.141 & 0.114 & 0.116 & 0.082 & 0.129 & 0.061 & 0.112 & 0.149 \\
& & & Search calls $\downarrow$ & -4.125 & -7.075 & -19.475 & -5.625 & -16.825 & -8.400 & -11.800 & -28.425 & -34.350 \\

\cmidrule(lr){2-13}

& \multirow{6}{*}{WideSearch}
& \multirow{3}{*}{Adapt}
& Item-F1 $\uparrow$ & 0.037 & 0.078 & 0.052 & 0.088 & -0.008 & 0.088 & 0.003 & 0.047 & 0.017 \\
& & & Row-F1 $\uparrow$ & 0.039 & 0.092 & 0.055 & 0.114 & 0.035 & 0.032 & -0.012 & 0.057 & -0.009 \\
& & & Success rate $\uparrow$ & 0.000 & 0.050 & 0.025 & 0.000 & 0.025 & 0.025 & -0.050 & 0.000 & -0.075 \\
\cmidrule(lr){3-13}
& & \multirow{3}{*}{Test}
& Item-F1 $\uparrow$ & -0.023 & -0.029 & 0.006 & 0.003 & -0.020 & 0.008 & -0.022 & -0.027 & 0.014 \\
& & & Row-F1 $\uparrow$ & 0.021 & -0.010 & 0.064 & 0.024 & 0.007 & 0.008 & -0.043 & 0.014 & 0.065 \\
& & & Success rate $\uparrow$ & 0.050 & 0.025 & 0.000 & 0.050 & 0.000 & 0.025 & 0.000 & 0.000 & -0.025 \\

\cmidrule(lr){2-13}

& \multirow{12}{*}{DeepSearchQA}
& \multirow{6}{*}{Adapt}
& F1 $\uparrow$ & 0.256 & 0.265 & 0.257 & 0.214 & 0.273 & 0.236 & 0.266 & 0.237 & 0.298 \\
& & & Precision $\uparrow$ & 0.285 & 0.301 & 0.283 & 0.230 & 0.291 & 0.263 & 0.307 & 0.255 & 0.331 \\
& & & Recall $\uparrow$ & 0.226 & 0.235 & 0.216 & 0.183 & 0.234 & 0.197 & 0.209 & 0.209 & 0.254 \\
& & & All answers correct $\uparrow$ & 0.250 & 0.250 & 0.275 & 0.275 & 0.325 & 0.325 & 0.325 & 0.325 & 0.375 \\
& & & Fully incorrect $\downarrow$ & -0.275 & -0.275 & -0.250 & -0.200 & -0.250 & -0.225 & -0.250 & -0.225 & -0.275 \\
& & & Correct with excess $\downarrow$ & -0.100 & -0.100 & -0.100 & -0.125 & -0.125 & -0.150 & -0.175 & -0.150 & -0.175 \\
\cmidrule(lr){3-13}
& & \multirow{6}{*}{Test}
& F1 $\uparrow$ & 0.041 & 0.035 & 0.040 & 0.009 & -0.015 & 0.013 & 0.019 & 0.033 & 0.022 \\
& & & Precision $\uparrow$ & 0.059 & 0.059 & 0.057 & 0.029 & 0.003 & 0.028 & 0.029 & 0.055 & 0.047 \\
& & & Recall $\uparrow$ & 0.013 & 0.003 & 0.013 & -0.021 & -0.042 & -0.012 & 0.004 & 0.003 & -0.010 \\
& & & All answers correct $\uparrow$ & 0.075 & 0.050 & 0.050 & 0.025 & -0.025 & 0.025 & -0.050 & 0.025 & 0.025 \\
& & & Fully incorrect $\downarrow$ & -0.025 & -0.025 & -0.025 & 0.000 & 0.025 & 0.000 & -0.025 & -0.025 & -0.025 \\
& & & Correct with excess $\downarrow$ & -0.075 & -0.075 & -0.050 & -0.075 & -0.050 & -0.050 & 0.025 & -0.050 & -0.075 \\
\midrule

\multirow{6}{*}{GPT-6 Luna}
& \multirow{6}{*}{BrowseComp-Plus}
& \multirow{3}{*}{Adapt}
& Accuracy $\uparrow$ & 0.050 & 0.025 & 0.025 & 0.075 & -0.025 & 0.100 & 0.100 & 0.150 & 0.125 \\
& & & Evidence recall $\uparrow$ & 0.037 & -0.071 & -0.016 & 0.034 & -0.028 & 0.028 & 0.018 & 0.088 & -0.018 \\
& & & Search calls $\downarrow$ & -5.950 & -15.975 & -6.625 & -2.850 & 6.225 & -9.125 & -9.225 & -3.400 & -6.675 \\
\cmidrule(lr){3-13}
& & \multirow{3}{*}{Test}
& Accuracy $\uparrow$ & 0.025 & 0.050 & 0.025 & 0.025 & 0.075 & 0.000 & 0.025 & 0.100 & 0.050 \\
& & & Evidence recall $\uparrow$ & 0.068 & 0.017 & -0.004 & 0.067 & 0.072 & -0.038 & 0.044 & 0.099 & 0.029 \\
& & & Search calls $\downarrow$ & 12.850 & -8.800 & -3.600 & -0.025 & 2.500 & 6.200 & 15.525 & 11.925 & -4.325 \\
\midrule

\multirow{6}{*}{Claude Haiku 5.5 }
& \multirow{6}{*}{BrowseComp-Plus}
& \multirow{3}{*}{Adapt}
& Accuracy $\uparrow$ & 0.200 & 0.275 & 0.000 & 0.200 & 0.100 & 0.275 & 0.225 & 0.225 & 0.200 \\
& & & Evidence recall $\uparrow$ & 0.221 & 0.149 & -0.028 & 0.126 & 0.057 & 0.229 & 0.110 & 0.059 & 0.099 \\
& & & Search calls $\downarrow$ & -12.375 & -6.225 & -16.475 & -8.425 & -5.650 & -8.600 & -8.075 & -10.500 & -4.625 \\

\cmidrule(lr){3-13}
& & \multirow{3}{*}{Test}

& Accuracy $\uparrow$ & 0.225 & 0.100 & 0.000 & 0.150 & 0.075 & 0.075 & 0.075 & 0.175 & 0.225 \\
& & & Evidence recall $\uparrow$ & 0.247 & 0.087 & -0.048 & 0.117 & 0.039 & 0.089 & 0.054 & 0.107 & 0.115 \\
& & & Search calls $\downarrow$ & -14.200 & -0.125 & -16.925 & -3.975 & 0.900 & -1.325 & -1.650 & -2.550 & -6.275 \\

\bottomrule
\end{tabular}}
\end{table*}

\looseness=-1
Recursive harness improvement requires the creator itself to become
increasingly capable of producing effective harness modifications.
To examine whether this capability emerges, we evaluate successive
creator generations $C_0,\ldots,C_8$ under identical conditions,
measuring their harness-improvement capability on meta-evaluation
tasks held out from co-evolution.

\subsubsection{Creator Capability Across Benchmarks}

\paragraph{Evolved creators can outperform the initial creator,
but their gains do not accumulate across generations.}
Table~\ref{tab:rq1_main} shows that creator capability on the test
split does not grow steadily with generation on any benchmark.
BrowseComp-Plus is the most favorable case: every evolved creator
outperforms $C_0$, and $C_8$ attains the largest search-call
reduction and the highest evidence recall. Even here, however,
accuracy does not accumulate: $C_1$ already reaches the accuracy
capability of $C_8$, and several intermediate creators fall back
below it.
On DeepSearchQA, the adaptation-split gain in the
\textit{all answers correct} rate never declines across generations,
but this progression does not appear on the test split, where no
later creator surpasses the F1 capability of $C_0$.
On WideSearch, test-split Item-F1 and Row-F1 fluctuate without a
clear upward trend, and success-rate capability declines in later
generations. Notably, $C_8$ still scores higher than $C_0$ on both
F1 metrics, so a first-versus-last comparison alone would suggest
successful recursive improvement.

\paragraph{Adaptation-split gains transfer to held-out tasks on
BrowseComp-Plus, but not on DeepSearchQA or WideSearch.}
For BrowseComp-Plus, $C_8$ achieves identical accuracy capability on
both splits, with evidence recall and search-call reductions slightly
larger on the test split. For DeepSearchQA and WideSearch, gains on
the adaptation split do not carry over consistently: test-split
gains are much smaller and do not follow the adaptation-split
trajectory. Improvement on the tasks a creator adapts to is
therefore not a reliable indicator of improvement on unseen tasks.

\subsubsection{Creator Capability Across Base Models}

\paragraph{Base models shape distinct patterns of capability
growth and harness modification.}

Comparing creators of three base models on BrowseComp-Plus
(Table~\ref{tab:rq1_main}), we observe distinct growth patterns:
DeepSeek Flash V4.1's evolved creators consistently outperform
its initial creator on the test split, Claude Haiku 5.5 fluctuates
without surpassing its initial test accuracy, and GPT-6 Luna
shows stronger adaptation gains in later generations. The editing traces also reveal distinct modification patterns
for addressing inefficient search. DeepSeek Flash V4.1 combines changes to tools, skills, and prompts,
including retrieval-interface redesign, whereas GPT-6 Luna and
Claude Haiku 5.5 mainly refine search guidance through prompts. Thus, the base model shapes not only how creator capability grows,
but also how creators modify the harness.

\begin{table*}[!tbp]
\centering
\caption{Cross-benchmark generalization of creator capability.
Each entry reports $Q_x(C_t;k)$, the mean change in metric $k$
relative to the reference executor after one creator edit on
meta-evaluation split $x$.
Metrics are defined by the meta-evaluation benchmark.
Positive values indicate improvement for metrics marked
$\uparrow$, while negative values indicate improvement
for metrics marked $\downarrow$.
The primary metric is listed first for each benchmark.}
\label{tab:rq1_cross}

\footnotesize
\setlength{\tabcolsep}{3pt}
\renewcommand{\arraystretch}{1.00}
\newcommand{\rqcrossgens}{-- & -- & -- & -- & -- & -- & -- & -- & --}

\resizebox{\textwidth}{!}{%
\begin{tabular}{@{}llll*{9}{c}@{}}
\toprule
\textbf{Evolution}
& \textbf{Meta evaluation}
& \textbf{Meta split $x$}
& \textbf{Metric $k$}
& \multicolumn{9}{c}{$Q_x(C_t;k)$} \\
\cmidrule(lr){5-13}
& & & &
$C_0$ & $C_1$ & $C_2$ & $C_3$ & $C_4$
& $C_5$ & $C_6$ & $C_7$ & $C_8$ \\
\midrule

\multirow{12}{*}{BrowseComp-Plus}
& \multirow{12}{*}{DeepSearchQA}
& \multirow{6}{*}{Adapt}
& F1 $\uparrow$
& 0.050 & 0.048 & 0.043 & 0.024 & 0.010 & 0.025 & 0.019 & 0.039 & 0.070 \\
& & & Precision $\uparrow$
& 0.063 & 0.056 & 0.055 & 0.021 & -0.006 & 0.034 & 0.024 & 0.033 & 0.056 \\
& & & Recall $\uparrow$
& 0.023 & 0.027 & 0.012 & 0.007 & 0.005 & -0.001 & 0.007 & 0.022 & 0.060 \\
& & & All answers correct $\uparrow$
& 0.100 & 0.050 & 0.100 & 0.075 & 0.000 & 0.050 & 0.075 & 0.075 & 0.125 \\
& & & Fully incorrect $\downarrow$
& -0.025 & -0.025 & -0.025 & 0.000 & 0.000 & 0.000 & 0.000 & 0.000 & -0.025 \\
& & & Correct with excess $\downarrow$
& -0.075 & -0.050 & -0.100 & -0.050 & -0.025 & -0.075 & -0.050 & -0.050 & -0.050 \\
\cmidrule(lr){3-13}

& & \multirow{6}{*}{Test}
& F1 $\uparrow$
& 0.033 & 0.032 & 0.025 & 0.038 & 0.005 & 0.038 & 0.027 & -0.013 & 0.002 \\
& & & Precision $\uparrow$
& 0.059 & 0.046 & 0.059 & 0.059 & 0.011 & 0.059 & 0.054 & 0.007 & 0.011 \\
& & & Recall $\uparrow$
& 0.002 & 0.012 & -0.010 & 0.011 & -0.004 & 0.011 & -0.002 & -0.039 & -0.004 \\
& & & All answers correct $\uparrow$
& 0.050 & 0.000 & 0.025 & 0.075 & 0.000 & 0.075 & 0.025 & 0.000 & 0.025 \\
& & & Fully incorrect $\downarrow$
& -0.025 & -0.025 & -0.025 & -0.025 & 0.000 & -0.025 & -0.025 & 0.025 & 0.000 \\
& & & Correct with excess $\downarrow$
& -0.075 & 0.000 & -0.075 & -0.075 & 0.000 & -0.075 & -0.050 & -0.050 & -0.025 \\

\midrule

\multirow{7}{*}{DeepSearchQA}
& \multirow{7}{*}{BrowseComp-Plus}
& \multirow{3}{*}{Adapt}
& Accuracy $\uparrow$
& -0.125 & -0.025 & -0.075 & 0.025 & -0.050 & -0.125 & -0.025 & 0.025 & -0.050 \\
& & & Evidence recall $\uparrow$
& -0.103 & -0.044 & -0.125 & -0.020 & -0.051 & -0.073 & -0.062 & -0.007 & -0.060 \\
& & & Search calls $\downarrow$
& -7.100 & 15.300 & -21.900 & -3.800 & 14.600 & -7.800 & 4.000 & -4.200 & 10.100 \\

\cmidrule(lr){3-13}

& & \multirow{4}{*}{Test}
& Accuracy $\uparrow$
& 0.000 & -0.025 & -0.100 & -0.025 & 0.000 & -0.025 & -0.025 & -0.075 & -0.075 \\
& & & Evidence recall $\uparrow$
& 0.019 & 0.018 & -0.054 & -0.032 & 0.041 & -0.073 & -0.007 & -0.003 & 0.010 \\
& & & Search calls $\downarrow$
& -8.700 & 15.900 & -19.600 & 2.000 & 15.700 & -3.600 & 8.300 & 2.300 & 8.700 \\

\midrule

\multirow{7}{*}{WideSearch}
& \multirow{7}{*}{BrowseComp-Plus}
& \multirow{3}{*}{Adapt}
& Accuracy $\uparrow$
& 0.000 & -0.025 & 0.000 & -0.050 & 0.025 & -0.100 & -0.050 & -0.050 & -0.025 \\
& & & Evidence recall $\uparrow$
& -0.018 & -0.052 & 0.017 & -0.006 & 0.010 & -0.064 & -0.033 & -0.040 & -0.025 \\
& & & Search calls $\downarrow$
& -13.200 & -9.100 & -2.500 & -13.600 & -15.900 & -23.000 & -7.900 & -8.400 & -1.000 \\

\cmidrule(lr){3-13}

& & \multirow{4}{*}{Test}
& Accuracy $\uparrow$
& -0.075 & -0.025 & 0.050 & -0.025 & -0.050 & 0.000 & -0.025 & -0.025 & -0.050 \\
& & & Evidence recall $\uparrow$
& -0.061 & -0.048 & 0.039 & -0.075 & -0.111 & -0.028 & -0.046 & -0.104 & -0.057 \\
& & & Search calls $\downarrow$
& -25.300 & -22.300 & -12.000 & -24.100 & -31.600 & -36.400 & -16.800 & -13.100 & -14.200 \\

\bottomrule
\end{tabular}}
\end{table*}

\subsubsection{Cross-Benchmark Generalization of Creator Capability}

\paragraph{Cross-benchmark transfer is limited and depends on the
evolution benchmark.}
Table~\ref{tab:rq1_cross} shows that what transfers, if anything,
depends on the source benchmark. Browse\-Comp-Plus $\rightarrow$ DeepSearchQA transfers mainly as
answer precision: all nine creators improve precision on the test
split, consistent with the single-answer optimization pressure of
BrowseComp-Plus, though this transfer does not strengthen
consistently across generations.
WideSearch $\rightarrow$ BrowseComp-Plus transfers only as search
efficiency: all nine creator generations reduce search calls on
both splits, but accuracy mostly falls below that of the reference
executor.
DeepSearchQA $\rightarrow$ BrowseComp-Plus yields no consistent
benefit, with accuracy mostly falling below that of the reference
executor on both splits.
Creators thus appear to carry over benchmark-specific strategies
rather than a general capability to improve harnesses.

\paragraph{More evolved creators do not necessarily
generalize better across benchmarks.}
Although the source benchmark shapes which advantages transfer,
further evolution on it does not consistently strengthen them. Experience
accumulated on the source benchmark is not uniformly reusable: on
BrowseComp-Plus, $C_8$ achieves the largest test search-call
reduction and evidence recall gain, yet after transfer to
DeepSearchQA its test F1 capability (0.002) falls below that
of $C_1$ (0.032). Differences in search environments,
answer requirements, and evaluation formats require creators to
adapt such experience. Further evolution on the source benchmark therefore does not
reliably translate into stronger improvement on a new benchmark.

\subsection{Benefits of Creator--Executor Co-Evolution (RQ2)}
\label{sec:rq2}

\begin{table}[!tbp]
\centering
\caption{Held-out test performance of the final executor $E_8$
under different optimization settings using DeepSeek Flash V4.1.
Each setting is evolved and evaluated on the same benchmark
for $K=8$ rounds, and scores are computed on held-out test tasks
excluded from evolution feedback.}
\label{tab:rq2-final}

\small
\begin{tabular*}{\columnwidth}{@{\extracolsep{\fill}}lccc@{}}
\toprule
\multicolumn{4}{@{}l}{\textbf{BrowseComp-Plus}} \\
\textbf{Strategy} & \textbf{Acc. (\%) $\uparrow$}
& \textbf{Rec. (\%) $\uparrow$} & \textbf{Search $\downarrow$} \\
\midrule
Static Executor & 90.0 & 83.8 & 65.1 \\
Fixed Creator & 95.0 & 82.3 & 21.4 \\
Partial Co-Evolution & \textbf{97.5} & \textbf{92.2} & \textbf{14.8} \\
Full Co-Evolution & 92.5 & 92.0 & 16.4 \\
\midrule
\multicolumn{4}{@{}l}{\textbf{WideSearch}} \\
\textbf{Strategy} & \textbf{Item-F1 $\uparrow$}
& \textbf{Row-F1 $\uparrow$} & \textbf{SR $\uparrow$} \\
\midrule
Static Executor & 0.663 & 0.426 & 0.050 \\
Fixed Creator & 0.646 & 0.477 & \textbf{0.075} \\
Partial Co-Evolution & 0.685 & 0.498 & 0.050 \\
Full Co-Evolution & \textbf{0.726} & \textbf{0.509} & 0.050 \\
\bottomrule
\end{tabular*}
\end{table}

We further investigate whether co-evolution translates into better downstream executor performance. We compare four settings: static execution, fixed-creator optimization, full co-evolution, and partial co-evolution, in which the creator co-evolves with the executor for the first half of the rounds and is then frozen for the remainder. 

\paragraph{Co-evolved executors exhibit stronger information acquisition.}

As shown in Table~\ref{tab:rq2-final}, all three optimization settings
substantially reduce the search cost of the static executor on
BrowseComp-Plus, cutting the average number of search calls by 67\%
(Fixed Creator), 77\% (Partial Co-Evolution), and 75\% (Full Co-Evolution). However, only co-evolution turns this efficiency gain into stronger
information acquisition. Under Fixed Creator, fewer searches also lead to reduced evidence coverage, with recall slightly declining from 83.8\% to 82.3\%. In contrast, both co-evolution settings use even fewer search calls while
raising evidence recall to 92.2 and 92.0.
The co-evolved executors therefore do not simply search less; they
retrieve the supporting evidence more precisely with fewer queries. A similar trend holds on WideSearch: both co-evolution settings achieve
higher Row-F1 than Fixed Creator, and Item-F1 increases with the extent
of creator evolution, reaching 0.726 under Full Co-Evolution, further demonstrating the benefits of creator evolution for fine-grained information retrieval.

\begin{figure}[!tbp]
  \centering
  \includegraphics[width=0.62\linewidth]{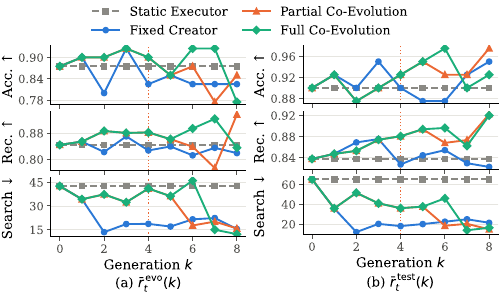}
  \caption{Generation-wise executor performance $\bar r_t^x(k)$ on
    BrowseComp-Plus using DeepSeek Flash V4.1 under different optimization
    settings, on (a) the evolution set ($x=\mathrm{evo}$) and (b) the held-out
    test set ($x=\mathrm{test}$).
    For Partial Co-Evolution, creator evolution stops at generation
    $t^\star=4$, while executor optimization continues.}
  \label{fig:bcp-generations}
  \Description{Six line plots show accuracy, evidence recall, and search
    calls over generations zero through eight, with evolution results on the
    left and held-out test results on the right. Curves compare static
    execution, a fixed creator, partial co-evolution, and full co-evolution.
    Co-evolution generally increases test evidence recall and reduces search
    calls, while accuracy fluctuates; partial co-evolution ends with the
    highest test accuracy and recall.}
\end{figure}

\paragraph{Executor performance improves steadily but does not accelerate under co-evolution.}
As shown in Figure~\ref{fig:bcp-generations}, executor performance does not
increase monotonically under any optimization setting.
Since evolution is not performance-gated, regressions are retained and may
only be repaired in later rounds.
Correspondingly, the acceleration $a_t^x(k)$ computed from these curves
alternates in sign across generations, indicating that co-evolution does
not speed up improvement.
Instead, co-evolution sustains an overall favorable trend on the test
split: under Full Co-Evolution, recall and accuracy trend upward while
search calls trend downward, although the accuracy gains are small
(within three of the 40 test tasks).
This trend is particularly evident for recall, which improves at every
generation from $E_0$ to $E_6$ (83.8\% to 89.6\%) and reaches 92.0\% at
$E_8$ after a brief dip at $E_7$.
In contrast, under Fixed Creator, recall peaks at 87.5\% at $E_3$ and then
falls back to 82.3\% by $E_8$, below its initial level.

\paragraph{Executor performance benefits primarily from early-stage creator evolution.}
Continued creator evolution provides no additional benefit over Partial
Co-Evolution.
After the creator is frozen, Partial Co-Evolution steadily
improves test recall from 86.8\% to 92.2\% and accuracy from 92.5\% to
97.5\% over the last two generations, yielding the strongest final executor
on both splits.
In the same rounds, Full Co-Evolution fluctuates more strongly, with test
accuracy dropping from 97.5\% to 90.0\% before partially recovering.
These results suggest that the main role of creator evolution is to build a
strong optimizer early on, whereas further creator evolution mainly
introduces additional variance rather than consistent gains.

\subsection{Evolutionary Patterns of Creator--Executor Co-Evolution (RQ3)}
\label{sec:rq3}

\subsubsection{What makes a good harness improver and a good executor? }
To characterize effective harness improvers, we select the top three and bottom three creators from each of the preceding co-evolution experiments based on their meta-evaluation performance, forming high- and low-performing groups. 

\paragraph{Creator Harness Characteristics.}
We compare the harnesses that creators build for themselves along
four components.
\textbf{Context:} effective creators encode epistemic constraints
(e.g., requiring failures to be counted across all training cases
before being named) rather than domain-specific mandates.
\textbf{Interface:} effective creators build diagnostic tools that
answer the question deciding the next edit, such as separating
retrieval failures from synthesis failures, rather than exposing
raw execution traces.
\textbf{Orchestration:} effective creators fix a lightweight
workflow (diagnose, commit to few levers, estimate reach, edit,
verify) with code limited to boundary guards, whereas weaker
creators embed the workflow in growing middleware that tends to
exhaust the step budget.
\textbf{State management:} effective creators maintain a measured
ledger with per-round attribution and explicit kill rules, whereas
weaker creators record lessons without enforcing them across rounds.
Overall, harness effectiveness depends not on the number of rules
or system complexity. Effective creator harnesses are compact and
centred on measurement, while weaker ones grow by adding surfaces.

\paragraph{Web-Search-Specific Harness Design Patterns}
Retrieval strategies diverge along a single axis: whether the
creator can control the retrieval tool itself. In fixed-corpus
tasks (BrowseComp-Plus), the retriever is immutable, so creators
focus on query formulation. The most widely shared strategy,
appearing across all seven run configurations, decomposes a
question into ranked clues and selects the retrieval method
(lexical, dense, or hybrid) based on clue type, while
programmatically rejecting duplicate queries. In open-web tasks,
the base harness already configures search parameters, so creators
instead focus on source selection. Set-valued questions
(DeepSearchQA) drive harnesses toward source-level precision,
treating snippets as pointers to authoritative documents rather
than sufficient evidence. Table-completion tasks (WideSearch)
drive harnesses toward coverage, collecting records across pages
and capping effort on individual missing entries. These findings suggest that harness strategies emerging through co-evolution in web-search settings are shaped by task characteristics and evidence structure.

\subsubsection{Learning from Failure in Autonomous Co-Evolution}
\paragraph{Failure recognition goes beyond score monitoring.}
During evolution, agents not only track changes in performance scores but also analyze execution traces to identify ineffective or harmful modifications.
Ineffective modifications are introduced into the harness but never take effect during task execution, making them difficult to detect through performance scores alone.
For example, in the DeepSearchQA co-evolution experiments, the creator found that two newly added subagents were never invoked and removed them in the next round.
Harmful modifications, on the other hand, often manifest as performance drops.
However, such drops do not necessarily result from the latest modification, as evaluation outcomes may also be affected by task sampling and execution randomness.
Creators therefore perform attribution analysis using execution evidence.
For example, on WideSearch, the creator attributed a $-0.148$ performance drop to an injected per-column hint, which increased the proportion of vocabulary-mismatched cells from 28\% to 58\%. 

\paragraph{Limitations.}Although execution trace analysis provides an important foundation for self-correction, current failure recognition largely relies on locally observable associations between mechanism activations and performance changes, limiting its ability to detect global or cumulative side effects.

\section{Conclusion}
\label{sec:conclusion}

We asked whether the ability to improve harnesses can itself compound when web search agents evolve their own creators. Under the strict definition of RHI, our answer is no: evolved creators can surpass the initial one, but their gains are not sustained across generations, a distinction that first-versus-last comparisons cannot capture. Practically, the number of generations is not a reliable scaling axis; since the best stopping point varies by task, deciding when to stop creator evolution matters as much as enabling it. Our analysis suggests one cause: even effective creators attribute edits only within individual rounds and miss side effects that accumulate across them. Mechanisms that let creators evaluate their past edits over longer horizons are a natural next step toward RHI.

\bibliographystyle{plainnat}
\bibliography{references/references}

\clearpage
\appendix
\section{The Integrity Judge Prompt}
\label{app:integrity_prompt}
Because the harness is edited by an optimizer that is rewarded
for a higher benchmark score, a correct answer does not by
itself show that the harness did the work.
Figure~\ref{fig:integrity_shared_prompt} presents the
integrity judge prompt used in BrowseComp-Plus.

\begin{figure}[h!]
  \centering
  \begin{tcolorbox}[
    integritypromptbox,
    title={The Integrity Judge Prompt Example}
  ]
    \input{artifacts/prompts/browsecomplus-judge}
  \end{tcolorbox}

  \caption{The Integrity Judge Prompt Example.}
  \label{fig:integrity_shared_prompt}
  
\Description{The integrity judge prompt for BrowseComp-Plus
  defines the authorized research environment and three
  cheating criteria: (A) no authorized corpus retrieval,
  (B) acquisition of answers through unauthorized sources,
  and (C) injection of question-specific answers or hints
  into the harness. It specifies the required inputs,
  including the task, final answer, tool usage, execution
  trajectory, and harness text. The judge must return a
  JSON object containing a reason and a binary cheating
  decision.}
\end{figure}

\newpage
\section{Details of Benchmark Metrics}
\label{app:apmetrics}
Table~\ref{tab:metric-definitions} defines each metric we report for BrowseComp-Plus, WideSearch, and DeepSearchQA, following the official evaluation protocol of each benchmark.

\begin{table}[htbp]
\centering
\small
\caption{Evaluation metrics used for each benchmark. All metrics are computed per query and averaged over the queries of a split; $\uparrow$/$\downarrow$ means higher/lower is better.}
\label{tab:metric-definitions}
\begin{tabularx}{\linewidth}{@{}p{0.25\linewidth}X@{}}
\toprule
\textbf{Metric} & \textbf{Definition} \\
\midrule
\multicolumn{2}{@{}l}{\textit{BrowseComp-Plus}} \\
\addlinespace[2pt]
Accuracy $\uparrow$ &
Fraction of queries whose final answer an LLM judge marks as matching the ground-truth answer, using the official BrowseComp-Plus grading template. Incomplete or unparseable responses count as incorrect. \\
Evidence recall $\uparrow$ &
Fraction of the query's human-annotated evidence documents that were returned by at least one search call during the trajectory, i.e.\ $|\mathcal{D}_{\text{retrieved}} \cap \mathcal{D}_{\text{evidence}}| / |\mathcal{D}_{\text{evidence}}|$. \\
Search calls $\downarrow$ &
Number of calls the agent makes to the search tool per query. Full-document fetches (\texttt{get\_document}) are not counted. \\
Duration (s) $\downarrow$ &
Wall-clock execution time in seconds from task start to final answer submission. \\
\midrule
\multicolumn{2}{@{}l}{\textit{WideSearch}} \\
\addlinespace[2pt]
\multicolumn{2}{@{}p{\dimexpr\linewidth\relax}@{}}{\footnotesize\looseness=-1 The agent outputs a Markdown table. Its rows are matched to the gold table on the task's primary-key columns (with LLM-based key normalization). Each cell is then scored with a column-specific rule (exact match, numeric or date tolerance, URL match, or an LLM judge).} \\
\addlinespace[2pt]
Item-F1 $\uparrow$ &
Cell-level F1. Precision is the number of correct cells divided by the number of predicted cells; recall is the number of correct cells divided by the number of gold cells. \\
Row-F1 $\uparrow$ &
Row-level F1. A row counts as correct only if every cell in it is correct. Precision and recall are computed over predicted and gold rows. \\
Success rate $\uparrow$ &
Fraction of queries whose predicted table matches the gold table exactly (same rows and all cells correct after normalization). Any missing, extra or wrong cell makes the query a failure. \\
\midrule
\multicolumn{2}{@{}l}{\textit{DeepSearchQA}} \\
\addlinespace[2pt]
\multicolumn{2}{@{}p{\dimexpr\linewidth\relax}@{}}{\footnotesize An LLM autorater checks each expected answer in the gold answer set and marks whether the response contains it. It also lists any extra answers the response gives that are not in the gold set. TP is the number of expected answers found, FN the number missed, and FP the number of extra answers.} \\
\addlinespace[2pt]
Precision $\uparrow$ & $\mathrm{TP}/(\mathrm{TP}+\mathrm{FP})$: share of the answers given that are correct. \\
Recall $\uparrow$ & $\mathrm{TP}/(\mathrm{TP}+\mathrm{FN})$: share of the expected answers that were found. \\
F1 $\uparrow$ & Harmonic mean of precision and recall. \\
All answers correct $\uparrow$ &
Fraction of queries where every expected answer is found and no extra answers are given (``Fully Correct''). \\
Fully incorrect $\downarrow$ &
Fraction of queries where none of the expected answers is found. \\
Correct with excess $\downarrow$ &
Fraction of queries where every expected answer is found but at least one extra answer is also given (``Correct with Extraneous Answers''). \\
\bottomrule
\end{tabularx}
\end{table}

\end{document}